\documentclass[letterpaper]{article}
\usepackage{aaai2027} 
\copyrighttext{Accepted at the AAAI-27 workshops FinFM, AI4TS, and MultiRobust, Montr\'eal, Canada, 2027. Copyright \copyright\ 2027 by the authors.}
\usepackage[hyphens]{url} 
\usepackage{graphicx} 
\usepackage{natbib} 
\usepackage{caption} 
\usepackage{amsmath}
\usepackage{booktabs}
\usepackage{pgfplots}
\pgfplotsset{compat=1.18}
\title{When Backtests Lie: Execution Assumptions in Learned Market Making}
\author{
    Sunny Zhang,
    Katherine Shaw,
    Manas Kohli,
    Bosco Yu
}
\affiliations{
    University of Toronto\\
    Toronto, Ontario, Canada\\
    ssunny.zhang@mail.utoronto.ca,
    katherine.shaw@mail.utoronto.ca,
    manas.kohli@mail.utoronto.ca,
    boscoy.yu@mail.utoronto.ca
}

\begin{document}
\maketitle

\begin{abstract}
Learned market-making policies are judged by replaying historical order-book data through a
simulator, so their reported edge is only as reliable as that simulator's execution model. We
study this on 95 sessions of order-by-order (MBO) data for E-mini S\&P~500 futures (ES). Our
framework pairs a learned market model with a rule-based simulator that tracks our exact
position in each FIFO queue. We show that a single convention in the data feed is enough to
reverse a backtest's conclusion. The feed prints a fill record for an aggressing order at the
trade price before removing it from its old resting price; a queue simulator that treats that
record as a resting fill hands our orders phantom fills just as the market moves away. These
fills are rare (2--5\%) but strongly favourable: a depth-ladder strategy goes from $-\$2.3$k to
$+\$4.8$k per day, and its edge on a pre-registered holdout from $+0.017$ to $+0.158$ ticks per
fill. Two independently written simulators, ours and the default L3 FIFO setup of the
open-source HftBacktest, make the same mistake; after the correction they agree on 99.94\% of
fills. Under correct execution, no passive ES strategy we tested has positive gross edge, even
at 0.1\,ms latency, and gradient-boosted trees add no predictive signal over a ridge baseline. A
cross-market signal (ES leading Micro E-mini, MES) gives a significant edge per order
($+0.046$ ticks) that disappears once the policy must carry its inventory under a position
limit. Across six strategies and four execution models, the execution model alone moves
validation edge per fill by up to 0.41 ticks, more than the difference between any two
strategies under one model. Assumptions forced by missing data matter as much as bugs:
estimating queue position from L2 data, as any backtester without order IDs must, overstates
edge per fill by up to 0.03 ticks on held-out days, as large as the phantom-fill effect. We
propose cheap diagnostics that catch such errors and argue that execution
realism, not model capacity, is the binding constraint.
\end{abstract}

\section{Introduction}

Machine learning for market making increasingly follows a \emph{world-model} recipe
\citep{hafner2025dreamerv3}: learn how the market moves, simulate how one's own
orders would have been treated, and optimise a policy inside that simulation
\citep{spooner2018mm,frey2023jaxlob}. Every number such a pipeline reports, from fill rates to Sharpe ratios,
inherits the assumptions of the execution model. These assumptions are rarely reported and
almost never stress-tested, and a policy optimised against a flawed simulator will find and
exploit its flaws \citep{janner2019mbpo}.

We built such a pipeline for ES futures on full-depth, order-by-order data and found that its
most consequential component was not the forecaster but a single rule for interpreting fill
records. Our contributions are:
\begin{enumerate}
\item \textbf{A data convention that flips conclusions.} We identify how aggressor fill records
in CME MBO data create phantom fills in FIFO queue simulators, and show that it turns losing
strategies profitable on training days and on a pre-registered holdout (Section~\ref{sec:phantom}).
\item \textbf{A four-way execution-model comparison.} Six strategies under touch fills,
phantom fills, an exact FIFO queue and a strict queue rule: the execution model, not the
strategy, decides the sign of the result (Section~\ref{sec:grid}).
\item \textbf{Independent confirmation.} HftBacktest's L3 FIFO model has the same behaviour.
With the records removed, the two engines agree on 99.94\% of fills (Section~\ref{sec:cross}).
\item \textbf{Queue position without order IDs.} Standard L2 queue-position estimates bias edge
per fill by $-0.005$ to $+0.03$ ticks against the exact queue, with the same sign on every
training and validation day (Section~\ref{sec:l2}).
\item \textbf{Diagnostics} that would have caught the errors early: a strict-rule gap, a
cross-engine check, and day-paired standard errors for comparing execution models
(Section~\ref{sec:diag}).
\item \textbf{What survives correct execution} (Section~\ref{sec:results}): no passive ES strategy is
profitable at any latency; extra model capacity adds no signal; and a real cross-market edge
disappears once evaluated as a policy rather than per order.
\end{enumerate}

\section{Setup}

\paragraph{Data.} Databento MBO data (\texttt{GLBX.MDP3}) \citep{databento2026mbo} for the ES front month: 50 sessions
from Aug~5 to Oct~14, 2026, split into train (Aug~5--Sep~16), validation (Sep~17--30) and test
(Oct~1--14), plus a 45-session holdout (Jun~1--Aug~4) whose evaluation criteria were written
before the data was downloaded. The roll week is excluded from fill statistics. Our book rebuild
matches Databento's MBP-10 top five levels on 100\% of 4.0M snapshots checked over two sessions,
with zero unknown order IDs over 50 sessions. For the cross-market study we add MES MBO for the 40 train and
validation sessions.

\paragraph{Pipeline.} A \emph{market model} (ridge regression on 26 order-book features,
time-of-day variance) forecasts the mid-price move at 1, 4, 15 and 60\,s and never sees our
orders. A \emph{known simulator} (a rule-based kernel, not learned) replays every MBO event,
applies a 20\,ms order latency, tracks our exact FIFO queue position, enforces a $\pm 5$
contract inventory cap and flattens before the close. It also places \emph{shadow orders}:
hypothetical 1-lots that fill by the same rules but do not change inventory, used to train a
\emph{fill model} (logistic fill probability and markout; cf.\ \citealp{lo2002econometric}). A decision rule combines both models
with inventory and acts every second. We compare a reservation-price rule without forecasts
(A0; \citealp{avellaneda2008hft}), the same rule with forecasts (Ridge), and a look-ahead rule that also uses the fill
model.

\paragraph{Fill rules.} A resting 1-lot at price $P$ fills when traded volume at $P$ exceeds
the quantity ahead of it, when price trades through $P$, or when a fill record hits an order
resting behind it at $P$ (the \emph{base} rule). The \emph{strict} rule drops the last
condition and requires volume to exceed the queue ahead by one, bounding how optimistic the
base rule is.

\paragraph{Metrics.} Gross edge per fill is $s\,(m_{t+h} - p)$ in ticks for side $s$, fill
price $p$ and mid $m$ at markout horizon $h$ (1\,s or 10\,s). Standard errors are clustered by
day. Fees are excluded unless stated (member fee $\approx 0.04$ ticks per side).

\section{Phantom Fills}\label{sec:phantom}

\paragraph{Mechanism.} In Databento's normalisation \citep{databento2026mbo}, trade and fill records do not change the
book; the following cancel or modify records do. When a resting order at $P$ is modified to a
marketable price and trades at $X \neq P$, the feed prints a fill for it \emph{at $X$} before the
record that removes it from $P$. A simulator that reads ``an order behind us at $P$ was filled''
as evidence that we were filled gives our order a fill at $P$ at exactly the moment the market
has moved through and away from it. Such fills are about 2\% of all fills in our simulator, with
an average markout of $+3.5$ ticks: a free gain. The fix is one condition: the rule applies only
when the fill price equals the order's resting price, since a resting order always fills at its
own price.

\paragraph{Impact.} Table~\ref{tab:flip} shows the same experiments before and after the fix.
Two strategies change sign, and the pre-registered holdout, which would have passed its edge bar,
falls to an edge indistinguishable from zero.

\begin{table}[t]
\centering\footnotesize\setlength{\tabcolsep}{3.5pt}
\begin{tabular}{@{}lrr@{}}
\toprule
Measure & Phantom & Correct \\
\midrule
Shadows at best, edge/fill & $-0.026$ & $-0.063$ \\
Non-clearing fills, edge/fill & $+0.138$ & $+0.057$ \\
2 behind best, train/val & $+0.047$\,/\,$+0.022$ & $-0.074$\,/\,$-0.088$ \\
Ladder d2, train P\&L/day & $+\$4.8$k & $-\$2.3$k \\
Ladder d2, val P\&L/day & $-\$2.5$k & $-\$10.0$k \\
Holdout d2-calm, P\&L/day & $+\$2.3$k & $+\$0.7$k\,$\pm\,0.9$k \\
Holdout d2-calm, edge/fill & $+0.158$ & $+0.017$\,$\pm\,0.021$ \\
\bottomrule
\end{tabular}
\caption{The same experiments with phantom fills (base rule before the fix) and with correct
execution. Edge in ticks per fill. Ladder P\&L at member fee. A 1-tick ES move is \$12.50 per contract.}
\label{tab:flip}
\end{table}

\section{Independent Confirmation}\label{sec:cross}

To rule out an artefact of our own code, we replayed the same events with the same scripted
decisions (quote both sides every second, plus a random on/off script that exercises cancels)
through HftBacktest's L3 FIFO queue model, using its Databento converter. Table~\ref{tab:cross}
reports totals over three sessions. With raw Databento records, HftBacktest produces 3.2\% more
fills and the loss per fill looks half as large, the same signature our simulator had before the
fix. With aggressor fill records removed, the engines match on 99.94\% of fills and inventory
paths agree on 99.2--100\% of seconds. A ten-record standalone reproduction and a patch are
included with our code.

\begin{table}[t]
\centering\footnotesize\setlength{\tabcolsep}{3.5pt}
\begin{tabular}{@{}lrrr@{}}
\toprule
Engine & Fills & Matched & Edge/fill \\
\midrule
Ours, base rule & 72{,}132 & --- & $-0.062$ \\
Ours, strict rule & 71{,}066 & 96.0\% & $-0.072$ \\
HftBacktest, aggressor fills removed & 72{,}127 & 99.94\% & $-0.063$ \\
HftBacktest, raw records & 74{,}442 & 95.4\% & $-0.031$ \\
\bottomrule
\end{tabular}
\caption{Cross-check on Aug~20, Sep~22 and Sep~29 (20\,ms latency, $\pm5$ cap, no fees). Matched:
share of fills matched to ours within 1\,ms. Edge: 10\,s markout per fill, ticks.}
\label{tab:cross}
\end{table}

\section{Execution Model vs.\ Strategy}\label{sec:grid}

To measure how much of a strategy's apparent edge comes from the execution model, we run the
same six strategies under four models: \emph{touch} (any trade at our price fills us, queue
ignored), \emph{phantom} (exact FIFO queue plus the aggressor-fill rule above, as in
HftBacktest's default), \emph{queue} (exact FIFO queue, corrected) and \emph{strict}. The
strategies are two kinds of 1-lot shadow orders (joining the back of the best every 5\,s, and
joining a new best level the moment it forms) and four real-order policies with a $\pm5$ cap:
A0 and three depth ladders. Nothing is refit between models.

\begin{table}[t]
\centering\footnotesize\setlength{\tabcolsep}{3.5pt}
\begin{tabular}{@{}lrrrr@{}}
\toprule
Strategy & Touch & Phantom & Queue & Strict \\
\midrule
Shadows, back of best & $+0.221$ & $-0.070$ & $-0.097$ & $-0.107$ \\
Shadows, new level & $+0.059$ & $-0.053$ & $-0.067$ & $-0.090$ \\
A0 & $+0.212$ & $-0.065$ & $-0.091$ & $-0.105$ \\
Ladder d0--2 & $+0.237$ & $-0.019$ & $-0.080$ & $-0.096$ \\
Ladder d1 & $+0.297$ & $-0.009$ & $-0.093$ & $-0.106$ \\
Ladder d2 & $+0.301$ & $+0.020$ & $-0.103$ & $-0.112$ \\
\midrule
\multicolumn{5}{@{}l}{\emph{P\&L per day, member fee (train, 27 days)}} \\
A0 & $+\$57.1$k & $-\$14.4$k & $-\$18.9$k & $-\$20.7$k \\
Ladder d1 & $+\$37.2$k & $+\$2.8$k & $-\$5.4$k & $-\$6.4$k \\
Ladder d2 & $+\$21.8$k & $+\$4.8$k & $-\$2.3$k & $-\$2.9$k \\
\bottomrule
\end{tabular}
\caption{Top: gross edge per fill (ticks, 10\,s markout) on 8 validation days; day-clustered SEs
are 0.005--0.036. Bottom: P\&L per day on train days (SE \$0.8--2.3k). 20\,ms latency.}
\label{tab:grid}
\end{table}

Table~\ref{tab:grid} shows the result. Under touch fills, every strategy is profitable
($+0.06$ to $+0.30$ ticks per fill), because about 80\% of real fills come from the level being
cleared and touch fills mostly replace these with fills that the queue would never have reached.
Phantom fills are subtler: they remove 21--90\% of the validation loss of five strategies and turn the sixth positive, and on
training days they make two ladders significantly profitable ($+\$2.8$k and $+\$4.8$k per day,
both $t > 2.5$). Under the corrected queue, every strategy loses on both train and validation
days. The spread between execution models (up to 0.41 ticks per fill) exceeds the spread between
strategies under any single model, and the ranking of strategies also changes: under phantom
fills the deepest ladder is best on validation days, under the correct queue it is worst.

\section{Queue Position Without Order IDs}\label{sec:l2}

Phantom fills are a bug; once known, they can be fixed. Most backtesters face a second problem
that cannot be fixed, because their data lacks order IDs. With only aggregated (L2) depth, a
simulator sees the queue at its price shrink but not whether the cancelled contracts were ahead
of or behind its order, so it must guess. Common open-source engines ship such guesses,
including HftBacktest's probabilistic queue models \citep{hftbacktest}. Because our MBO data
records every order, we can measure what the guess costs.

\paragraph{Models.} We add an L2 mode to our simulator. Reductions caused by trades come off the
front of the queue, as an L2 feed can infer from trade prints. A voluntary cancel of size $c$
at our price is split between the estimated quantity ahead $q_a$ and behind $q_b$: a share
$q_a^n/(q_a^n+q_b^n)$ comes off the front. We test $n=1$ (pro-rata), $n=3$, and a
\emph{risk-averse} rule that assumes every cancel came from behind. Fill-record evidence about
orders behind us needs order IDs, so the L2 mode cannot use it. We therefore compare under the
strict rule, which ignores that evidence in both modes. Strategies and latency are unchanged
(20\,ms, 1\,s markout). We report day-paired differences against the exact queue
(Section~\ref{sec:diag}).

\begin{table}[t]
\centering\footnotesize\setlength{\tabcolsep}{3.5pt}
\begin{tabular}{@{}lrrrr@{}}
\toprule
 & \multicolumn{2}{c}{Back of best} & \multicolumn{2}{c}{New level} \\
L2 model & Train & Val & Train & Val \\
\midrule
Exact queue (edge/fill) & $-0.099$ & $-0.115$ & $-0.071$ & $-0.083$ \\
\midrule
Pro-rata ($n=1$) & $+0.032$ & $+0.030$ & $+0.015$ & $+0.015$ \\
Power ($n=3$) & $+0.015$ & $+0.016$ & $+0.005$ & $+0.006$ \\
Risk-averse & $-0.006$ & $-0.005$ & $-0.004$ & $-0.004$ \\
\bottomrule
\end{tabular}
\caption{L2 queue estimates minus the exact MBO queue, edge per fill in ticks, strict rule,
shadow orders. Day-paired SEs are 0.0002--0.0012 on 27 train days and 0.0005--0.0030 on 8
validation days. Every 95\% CI excludes zero, and the sign is the same on every day.}
\label{tab:l2}
\end{table}

\paragraph{Results.} Table~\ref{tab:l2} shows the bias. Pro-rata overstates edge per fill by
0.03 ticks for orders joining the back of the queue, about the same as the phantom-fill bug on
the same orders (0.030). The risk-averse rule understates it slightly. The validation days
reproduce the training values to within one standard error, and the result does not depend on
latency between 1 and 50\,ms for back-of-queue orders. For new-level orders the bias shrinks at
1\,ms ($+0.008$ for pro-rata). Faster orders land nearer the front of a new level, where there
is less queue ahead to misattribute. The same mechanism shows up in policy P\&L. On training days, pro-rata improves
A0 by $\$6.1$k per day and the d1 ladder by $\$6.3$k per day (SE $\$0.2$--$0.3$k). Under the
base rule this takes the ladder from $-\$5.4$k to $+\$0.9$k, though not significantly. Under the
strict rule it stays negative ($-\$6.4$k to $-\$2.1$k). Under correct execution no strategy turns
profitable, but the choice between two standard L2 rules moves the result by as much as a
known simulator bug. Together the L2 rules span about 0.035 ticks per fill for back-of-queue
orders. That is larger than the phantom--queue gap for both shadow strategies in
Table~\ref{tab:grid}.

\section{Diagnostics}\label{sec:diag}

\paragraph{Strict-rule gap.} The base and strict rules should give nearly identical markouts
when the base rule is correct, because they differ only in rare queue edge cases. Before the
fix, the gap was about 0.04 ticks per fill (e.g.\ $-0.016$ vs $-0.055$ on one day at 5\,ms
latency). In the grid (Table~\ref{tab:grid}), the phantom--strict gap is 0.04--0.13 ticks per fill
on validation days, against 0.01--0.02 for the corrected queue. The gap was visible weeks before the bug was found,
and it is how the holdout eventually exposed it: its edge vanished under the strict rule.
Reporting every result under both rules costs one extra run.

\paragraph{Cross-engine check.} Running fixed, scripted decisions through two independently
written engines isolates execution from strategy. Disagreement concentrated in fills that the
other engine never produces points directly at the faulty rule.

\paragraph{Pair by day when comparing execution models.} Fills within a day share the same
market, so per-fill standard errors are too small \citep{petersen2009se}. On 27 training days, day-clustered SEs of
edge per fill are 1.7--3.4 times the per-fill i.i.d.\ SE (1\,s markout). Clustering on
intraday blocks of 1\,s to 30\,min does not close the gap, because the extra variance comes from
day-level shocks. The opposite error affects comparisons between execution models run on the
same days. Those day shocks are shared, so unpaired SEs are 4--22 times the day-paired SE. The
base--strict gap for back-of-queue orders (0.011 ticks) has $t=1.9$ unpaired but $t=15$ paired.
The $n=3$ L2 bias for new-level orders has $t=0.9$ versus $t=20$. Both are real, with the same
sign on all 27 days. Execution-model effects should be reported as day-paired differences, and
levels with day-clustered errors.

\section{What Survives Correct Execution}\label{sec:results}

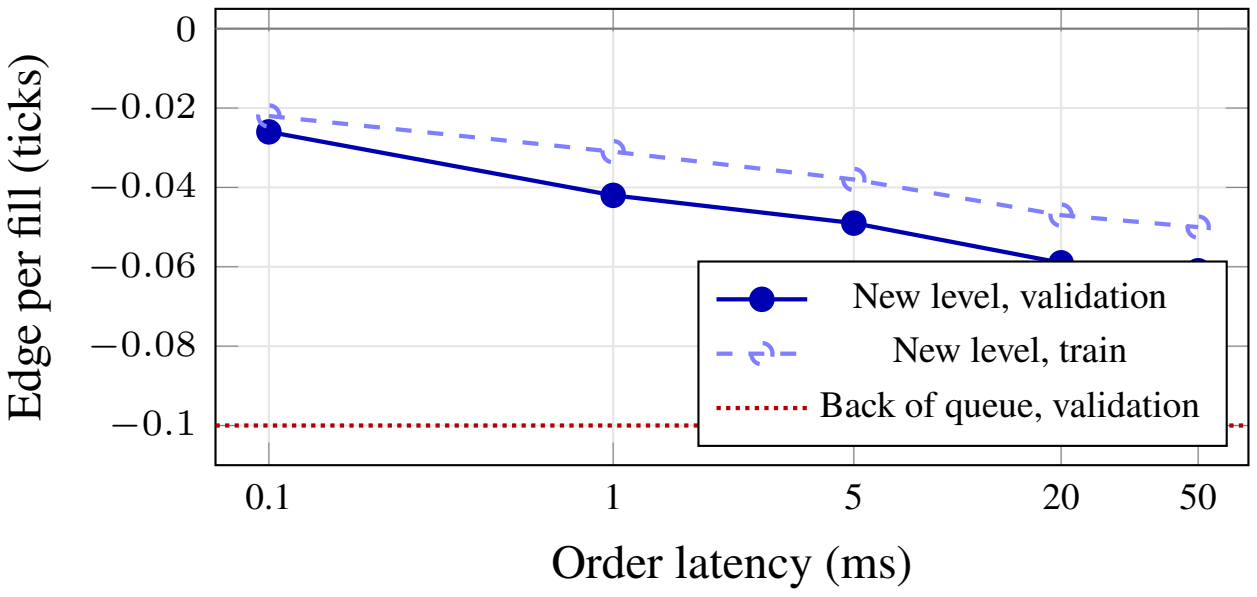
\begin{figure}[t]
\centering
\begin{tikzpicture}
\begin{axis}[
  width=\columnwidth, height=4.6cm,
  xmode=log, xlabel={Order latency (ms)}, ylabel={Edge per fill (ticks)},
  ymin=-0.11, ymax=0.005, xmin=0.07, xmax=70,
  xtick={0.1,1,5,20,50}, xticklabels={0.1,1,5,20,50},
  ytick={-0.1,-0.08,-0.06,-0.04,-0.02,0},
  yticklabel style={/pgf/number format/fixed},
  legend style={font=\scriptsize, at={(0.98,0.04)}, anchor=south east},
  tick label style={font=\scriptsize}, label style={font=\small},
  grid=major, grid style={gray!20}]
\addplot[mark=*, thick, blue!70!black] coordinates
  {(0.1,-0.026) (1,-0.042) (5,-0.049) (20,-0.059) (50,-0.061)};
\addlegendentry{New level, validation}
\addplot[mark=o, thick, dashed, blue!50] coordinates
  {(0.1,-0.022) (1,-0.031) (5,-0.038) (20,-0.047) (50,-0.050)};
\addlegendentry{New level, train}
\addplot[thick, red!70!black, densely dotted, domain=0.07:70] {-0.100};
\addlegendentry{Back of queue, validation}
\addplot[gray, domain=0.07:70] {0};
\end{axis}
\end{tikzpicture}
\caption{Queue racing in ES: orders posted the moment a new best price forms, by latency. Gross
edge per fill, 1\,s markout, before fees. Median queue ahead rises from 2 contracts (0.1\,ms) to
13 (50\,ms); the back-of-queue baseline has 30--35.}
\label{fig:latency}
\end{figure}

\paragraph{No passive ES strategy has positive gross edge.} On validation days, every policy
variant loses per fill: A0 $-0.088$ to $-0.091$, Ridge $-0.097$ to $-0.114$, look-ahead
$-0.05$ to $-0.15$ ticks. About 80\% of back-of-queue fills come from the whole price level
being cleared, and these lose about 0.14 ticks each. Speed helps but does not rescue the
strategy (Figure~\ref{fig:latency}): posting the instant a new price level forms cuts the loss
by 60--75\% relative to joining the back of the queue, yet stays negative down to 0.1\,ms.
Further search on train days (keeping orders behind the best, queue-share filters, overnight
sessions, mean reversion) found no positive candidate.

\paragraph{Model capacity is not the constraint.} Gradient-boosted trees on the same 26
features, trained on 27 days and evaluated on 8, match the ridge model at 1\,s and do worse at
longer horizons (Table~\ref{tab:capacity}). The ceiling is the information in one-second
snapshot features, not the flexibility of the model. The fill model shows the same split: fill
probability is learnable (log-loss skill 2.9\% over a queue-only model, CI excludes zero; well
calibrated), but the markout that decides profitability is not (correlation 0.000 with
realised value).

\begin{table}[t]
\centering\footnotesize\setlength{\tabcolsep}{3.5pt}
\begin{tabular}{@{}lrrrr@{}}
\toprule
Horizon & 1\,s & 4\,s & 15\,s & 60\,s \\
\midrule
Ridge & 0.181 & 0.092 & 0.024 & $-0.059$ \\
Boosted trees & 0.181 & 0.071 & 0.010 & $-0.053$ \\
\bottomrule
\end{tabular}
\caption{Correlation of forecasts with the realised mid move on validation days.}
\label{tab:capacity}
\end{table}

\paragraph{Edge per order is not the value of a policy.} ES and MES track the same index, and ES
is the more liquid of the two; E-mini futures are known to lead other index instruments in price
discovery \citep{hasbrouck2003intraday}. We tested one pre-registered rule: do not post (and cancel) an
MES order once ES's same-side best price has already moved through it. On a 5-day pilot the
guard passed its pre-registered bar (edge $+0.064$, SE 0.022, positive on all 5 days), and on all
27 train days it raised edge per fill from $-0.003$ to $+0.046$ (SE 0.012). Run as real orders
with an inventory cap, however, the edge is negative (Table~\ref{tab:mes}). The guard cancels
the side ES is moving against, so fills accumulate on one side; positive P\&L appears only when
the book may warehouse a large directional position. The edge also requires a fast ES feed: if
the guard reacts 50\,ms after the order latency, it is gone. Cancel timing is itself an
assumption that can create profit. If the simulator applies the 20\,ms latency to new orders
but processes guard cancels instantly, the capped policy shows $+0.18$ ticks per fill and
$+\$1.8$k per day before fees, positive on all 27 days. This holds under both fill rules and
involves no look-ahead. With a 100\,$\mu$s reaction (about the feed's own capture delay) it
falls to $+0.05$--$0.09$, and from 0.5\,ms it is negative under the strict rule. Simulators
that delay orders but not cancels are common, and for strategies built on racing to cancel
they decide the sign of the result; in live markets such races are won or lost in microseconds
\citep{aquilina2022races}.

\begin{table}[t]
\centering\footnotesize\setlength{\tabcolsep}{3.5pt}
\begin{tabular}{@{}lrrr@{}}
\toprule
Variant & Edge/fill & $|$Inv.$|$ & P\&L/day \\
\midrule
Shadow orders, guard & $+0.046$ & --- & --- \\
Policy, guard, cap 5 & $-0.015$ & 3.5 & $-\$245 \pm 165$ \\
Policy, guard, cap 20 & $-0.009$ & 14 & $+\$642 \pm 437$ \\
Policy, guard, cap 200 & $+0.030$ & 138 & $+\$1{,}414 \pm 4{,}710$ \\
Policy, no guard, cap 5 & $-0.012$ & 2.8 & $-\$1{,}003 \pm 183$ \\
\bottomrule
\end{tabular}
\caption{ES-guarded MES quoting, 27 train days, 20\,ms latency, 10\,s markout, before fees.
$|$Inv.$|$: mean absolute inventory in contracts.}
\label{tab:mes}
\end{table}

\section{Related Work}

\paragraph{Execution and queue position.} Classical market-making models
\citep{avellaneda2008hft} abstract execution into a fill intensity that depends only on distance
from the mid. Queue position drives the value of a passive order \citep{moallemi2017queue}, and
fill probability trades off against post-fill returns \citep{albers2025dilemma}. Fill models,
from econometric \citep{lo2002econometric} to deep \citep{maglaras2022fill}, take the simulator's
fills as labels, so phantom fills would contaminate them directly.

\paragraph{Simulators and learned policies.} Agent-based and GPU order-book simulators
\citep{byrd2020abides,frey2023jaxlob} support learning market-making policies
\citep{spooner2018mm}, but realism is usually judged by the stylised facts of the synthetic market
\citep{vyetrenko2020getreal}, not by whether the simulator fills \emph{our} orders correctly; we
isolate that question by replaying real data. Policies optimised inside a model exploit its errors
\citep{janner2019mbpo}, so execution flaws are a target, not noise. Deep order-book forecasters
\citep{zhang2019deeplob,kolm2023deepofi} report predictive gains, but predictive accuracy does not
imply trading value once fills are modelled at queue level.

\paragraph{Backtest validity.} Backtest overfitting \citep{bailey2017pbo} is a statistical
failure; phantom fills are a mechanical one that no amount of out-of-sample testing detects,
because the fault reproduces on fresh data.

\section{Limitations}

Our evidence covers one product family (CME equity-index futures) and one data vendor's
normalisation; other feeds may encode aggressor fills differently. Results are for a 1-lot
participant without exchange co-location, measured before fees. Validation uses 8--10 sessions,
and the model-capacity comparison is a single split without confidence intervals. Our L2 queue
rules are our own implementation of the published rule family, not another engine's code. Even
with the corrected rule, base and strict still differ by 0.01--0.02 ticks per fill on ES and
0.03--0.04 on MES. That is above the 0.01 we would expect from queue edge cases alone, and the
remaining gap is not explained. It bounds the precision of every absolute edge we report, but it
cancels in the paired comparisons of Section~\ref{sec:l2}.

\section{Conclusion}

In our pipeline, a one-line rule for reading fill records mattered more than the choice of
forecaster: it made losing strategies profitable, passed a holdout bar, and was shared by an
independent open-source engine. Without bugs, assumptions that missing data forces on the
simulator, such as where our order sits in an L2 queue or how fast a cancel lands, move results
by the same amount. We recommend that market-making backtests report results under a strict
fill rule alongside the default, and under more than one queue-position rule when order IDs are
unavailable. They should give order and cancel latency separately, report execution-model
effects as day-paired differences, and validate against a second engine on scripted decisions
before any strategy is evaluated.

\bibliography{refs}

\end{document}